\documentclass[twoside,11pt]{article}

\usepackage[abbrvbib,preprint]{jmlr2e}
\usepackage{amsmath,amssymb,bm,booktabs}
\usepackage{algorithm}
\usepackage{algorithmic}

\newcommand{\R}{\mathbb{R}}
\newcommand{\E}{\mathbb{E}}
\newcommand{\Prb}{\mathbb{P}}
\newcommand{\B}{\mathbb{B}}
\newcommand{\K}{\mathcal{K}}
\newcommand{\C}{\mathcal{C}}
\newcommand{\F}{\mathcal{F}}
\newcommand{\Ocal}{\mathcal{O}}
\newcommand{\Ot}{\widetilde{\mathcal{O}}}
\newcommand{\reg}{\mathrm{Reg}}
\newcommand{\tr}{\mathrm{tr}}
\newcommand{\proj}{\mathrm{proj}}
\newcommand{\Lip}{\mathrm{Lip}}
\newcommand{\Var}{\mathrm{Var}}
\newcommand{\KL}{\mathrm{KL}}
\newcommand{\Unif}{\mathrm{Unif}}
\newcommand{\1}{\mathbf{1}}

\usepackage{lastpage}
\jmlrheading{1}{2026}{1-\pageref{LastPage}}{12/26}{--}{26-0000}{Linzhe He and Lijun Zhang}
\ShortHeadings{Efficient Bandit Convex Optimization on General Convex Bodies}{He and Zhang}
\firstpageno{1}

\begin{document}

\title{Efficient Algorithms for Bandit Convex Optimization on General Convex Bodies}

\author{\name Linzhe He \email helz@lamda.nju.edu.cn \\
        \name Lijun Zhang \email zhanglj@lamda.nju.edu.cn \\
        \addr State Key Laboratory of Novel Software Technology, Nanjing University\\
        School of Artificial Intelligence, Nanjing University\\
        Nanjing 210023, China}

\editor{--}

\maketitle
\thispagestyle{plain} 

\begin{abstract}%
We study computationally efficient algorithms for bandit convex optimization with one-point feedback on general $d$-dimensional convex bodies. Existing analyses of the classical one-point gradient method of \citet{flaxman2005online} either incur an $\Ocal(T^{5/6})$ regret bound for bounded convex losses or require a Lipschitz assumption to achieve $\Ocal(T^{3/4})$. By increasing the domain contraction margin from $r$ to $r + r/d$ and bounding the played loss jointly with the linear gradient term, we derive a high-probability regret bound of $\Ocal(\min\{T, \sqrt{\kappa}[d(d+s)]^{1/4} T^{3/4}\})$ on any convex body sandwiched between concentric Euclidean balls of radii $1$ and $\kappa$, where $s = \log(1/\delta)$, under adaptive adversaries and conditionally centered subgaussian noise, without assuming Lipschitz continuity. For $s \ge d$ and $1 \le \kappa \le \sqrt{d}$, we establish a matching lower bound showing that one-point gradient descent is minimax optimal over this class of domains whenever $T \le d^3 s / \kappa^2$. For longer horizons ($T > d^3 s / \kappa^2$), isotropic exploration is suboptimal, while existing second-order methods solve constrained quadratic programs on every round. To address this computational bottleneck, we propose a projection-free second-order method that estimates local curvature from a single noisy observation using bounded spherical perturbations, updates the center and sampling matrix directly in $\Ocal(d^2)$ arithmetic operations, and triggers restarts via a single affine score evaluation. The method requires at most two gauge evaluations per round and achieves a high-probability regret bound matching the $\Omega(d\sqrt{sT})$ lower bound up to logarithmic factors, yielding $\Ocal(d^{3/2}\sqrt{T}\log^{3/2}(edT))$ regret at fixed confidence after affine preprocessing.
\end{abstract}


\section{Introduction}

In bandit convex optimization (BCO), a learner sequentially selects an action $a_t$ from a known $d$-dimensional convex body $\K \subset \R^d$ and observes only a scalar, possibly noisy loss value at $a_t$. The objective is to minimize cumulative regret relative to the best fixed action in hindsight over $T$ rounds. Because gradient information is unavailable, the learner must trade off immediate loss incurred during exploration against the value of local geometric information.

A central challenge in BCO is achieving optimal regret bounds with low per-round computational cost. The classical one-point gradient method of \citet{flaxman2005online} samples uniformly on a sphere of radius $r$ and performs a single Euclidean projected gradient step, requiring only one projection and $\Ocal(d)$ arithmetic operations per round. Despite its simplicity, existing analyses of this method yield $\Ocal(T^{5/6})$ expected regret for bounded convex losses and require an explicit Lipschitz assumption to reach $\Ocal(T^{3/4})$ \citep{flaxman2005online,hazan2026oco,lattimore2026banditbook}. On the other hand, recent second-order methods attain $\Ot(d^{3/2}\sqrt{T})$ high-probability regret against adaptive adversaries \citep{bakhtiari2026adversarial,mt}, but incur substantial per-round overhead. For instance, Smooth ONS \citep{bakhtiari2026adversarial} solves two constrained quadratic programs over intersections of up to $t$ ellipsoids at round $t$ of an epoch. This gap raises two fundamental questions: when is the simple one-point gradient method already minimax optimal, and how efficiently can second-order methods improve upon its guarantee for longer horizons?

We resolve both questions on general convex bodies. First, we refine the analysis of one-point gradient descent for bounded convex losses without Lipschitz assumptions. Let $\C_\kappa = \{\K : \B \subseteq \K \subseteq \kappa \B\}$ denote the class of convex bodies sandwiched between concentric Euclidean balls of radii $1$ and $\kappa$, and write $s = \log(1/\delta)$. By shrinking the feasible set of centers by $r + r/d$ instead of $r$, we apply the divergence theorem to bound the incurred loss and the linear gradient term simultaneously via convexity. This analysis establishes a high-probability regret bound of $\Ocal(\min\{T, \sqrt{\kappa}[d(d+s)]^{1/4} T^{3/4}\})$ against adaptive adversaries with conditionally centered subgaussian noise (Theorem~\ref{thm:ogd}). Moreover, we prove a matching lower bound over $\C_\kappa$ for $s \ge d$ and $1 \le \kappa \le \sqrt{d}$ whenever $T \le d^3 s / \kappa^2$, even under exact feedback and oblivious losses (Theorem~\ref{thm:lower}). In this regime, one-point gradient descent is minimax optimal up to universal constants, and no algorithm with unlimited computation can improve the worst-case rate.

Second, for horizons $T > d^3 s / \kappa^2$, the minimax lower bound scales as $\Omega(d\sqrt{sT})$, leaving room to improve upon the $T^{3/4}$ rate of isotropic exploration. Isotropic sampling wastes exploration budget in directions of high curvature while under-exploring flat directions. To adapt the exploration ellipsoid without solving constrained quadratic programs, we propose a second-order method driven by bounded random-length perturbations drawn from the first $d$ coordinates of a uniform vector on $\sqrt{3d}\,\mathbb{S}^{3d-1}$. Using the exact Stein kernel of this distribution, a single noisy loss observation produces an unbiased gradient estimate and a positive-semidefinite-in-expectation curvature estimate. The algorithm updates the center and sampling matrix directly via rank-one operations, handles infeasibility through radial extension, and tests for epoch restarts by evaluating a single affine score at the new center. Each round requires $\Ocal(d^2)$ arithmetic operations, $\Ocal(d^2)$ memory, and at most two gauge evaluations (ray-boundary queries). The resulting regret bound matches the $\Omega(d\sqrt{sT})$ lower bound up to logarithmic factors (Theorem~\ref{thm:second_order}), and after affine preprocessing achieves $\Ocal(d^{3/2}\sqrt{T}\log^{3/2}(edT))$ regret at fixed confidence on arbitrary convex bodies.

Our main contributions are summarized as follows:
\begin{itemize}
\item \textbf{Tight analysis of one-point gradient descent.} We improve the $\Ocal(T^{5/6})$ expected regret bound of \citet{flaxman2005online} for bounded convex losses to a high-probability $\Ocal(T^{3/4})$ bound without Lipschitz assumptions, using the same spherical estimator and Euclidean projection (Theorem~\ref{thm:ogd}).
\item \textbf{Matching minimax lower bounds.} We characterize the horizon regime $T \le d^3 s / \kappa^2$ in which one-point gradient descent is minimax optimal over $\C_\kappa$, and establish a universal $\Omega(\min\{T, (ds)^{1/4}T^{3/4}, d\sqrt{sT}\})$ lower bound on every convex body (Theorem~\ref{thm:lower}).
\item \textbf{Projection-free second-order exploration.} We design a second-order algorithm requiring $\Ocal(d^2)$ arithmetic operations and at most two gauge queries per round, eliminating the constrained quadratic programs of existing methods while reducing the logarithmic factor at fixed confidence to $\log^{3/2}(edT)$ (Theorem~\ref{thm:second_order}).
\end{itemize}

\section{Related Work}

This section reviews existing approaches to bandit convex optimization along three technical directions: first-order zeroth-order methods, second-order and optimal-rate methods, and minimax lower bounds.

\subsection{First-Order Bandit Convex Optimization}

Spherical one-point gradient descent \citep{flaxman2005online} estimates gradients via uniform perturbations on a sphere and performs Euclidean projected updates. Existing $T^{3/4}$ analyses of this method rely on a global Lipschitz assumption \citep{hazan2026oco,lattimore2026banditbook}. Without Lipschitz continuity, the standard argument restricts to a shrunken domain to obtain a local Lipschitz constant, degrading the expected regret to $\Ocal(T^{5/6})$ at fixed dimension. Self-concordant barrier methods remove the Lipschitz assumption by adapting the sampling ellipsoid to the boundary geometry; under exact feedback, ellipsoidal sampling with a $\vartheta$-self-concordant barrier achieves $\Ocal(\sqrt{d}(\vartheta\log T)^{1/4}T^{3/4})$ expected regret \citep{lattimore2026banditbook}. In contrast, Theorem~\ref{thm:ogd} achieves the $T^{3/4}$ rate on general convex bodies using spherical sampling and Euclidean projection alone, even under adaptive losses and noisy feedback.

\subsection{Second-Order and $\Ot(\sqrt{T})$ Methods}

Information-theoretic and kernel-based methods established the first $\Ot(\sqrt{T})$ regret bounds in one dimension \citep{bubeck2015bandit} and in higher dimensions \citep{bubeck2016multi,bubeck2021kernel}. For oblivious losses, \citet{lattimore2020improved} obtained $\Ot(d^{5/2}\sqrt{T})$ regret. To design computationally tractable algorithms with optimal horizon dependence, second-order methods estimate both gradient and local curvature from a single random-length perturbation \citep{suggala2021efficient,lattimore2023second}. Extending this mechanism to adversarial losses via radial extensions, \citet{fokkema2024onmbandit} achieved $\Ot(d^{7/2}\sqrt{T})$ regret. Subsequent second-order algorithms sharpened the dimension dependence to $\Ot(d^{3/2}\sqrt{T})$ against adaptive adversaries \citep{mt,bakhtiari2026adversarial}.

Despite achieving near-optimal regret, existing $\Ot(d^{3/2}\sqrt{T})$ methods on general convex bodies incur high per-round computational costs. Smooth ONS \citep{bakhtiari2026adversarial} solves two constrained quadratic programs per round over the intersection of a shrunken domain with up to $t$ ellipsoids. The real-arithmetic method of \citet{mt} updates the sampling matrix in $\Ocal(d^2)$ time but still performs two constrained projections per round, while their weak-membership variant requires polynomial bit complexity. Algorithm~\ref{alg:second_order} extends $\Ocal(d^2)$ arithmetic complexity to general convex bodies (with two gauge queries), removes both orthogonal basis maintenance and center projection, and improves the fixed-$d$ bound to $\Ocal(\sqrt{T}\log T)$.

\subsection{Minimax Lower Bounds}

Minimax lower bounds in BCO depend on the adversary model, feedback noise, and domain geometry. On a one-dimensional interval, \citet{gao2026minimax} established minimax expected rates of $\Theta(\sqrt{T\log(2T)})$ for adversarial losses and $\Theta(\sqrt{T})$ for a fixed noisy objective. For a fixed Lipschitz loss on the Euclidean ball in high dimension, \citet{rajaraman2026pricehiddencurvatureimproved} proved expected regret lower bounds of $\Omega(\sqrt{d}T^{3/4})$ for $d^2 \le T \le d^{10/3}$ and $\Omega(d^{4/3}\sqrt{T})$ for $T \ge d^{10/3}$. Using a hidden-minimizer quadratic construction \citep{bakhtiari2025thompson}, \citet{mt} proved a high-probability lower bound of
\[
Q_\delta(\K) \ge \Omega\!\left(\frac{d^{3/2}\sqrt{T}}{\log d} + \frac{d\sqrt{sT}}{\log d\sqrt{\log T}}\right)
\]
on every convex body when $d \ge 4 \cdot 10^6$, $T \ge d^{10}$, $\delta < 1/2$, and $s \le T/d^6$, with the second term holding for oblivious losses when $s \ge 60$. Theorem~\ref{thm:lower} removes the logarithmic factors and relaxes the restrictions on $d$, $s$, and $T$ for the $d\sqrt{sT}$ term, while also capturing the geometry-dependent $\sqrt{\kappa}(ds)^{1/4}T^{3/4}$ regime over $\C_\kappa$.

\section{Problem Formulation}

Let $\K \subset \R^d$ be a known compact convex body with nonempty interior. The horizon $T \ge 1$ and failure probability $\delta \in (0,1)$ are known to the learner. Throughout the paper, we set
\[
s = \log(1/\delta), \qquad k = d + s.
\]
We write $\B = \{x \in \R^d : \|x\| \le 1\}$ for the Euclidean unit ball, $\B_1^d = \{x \in \R^d : \|x\|_1 \le 1\}$ for the unit $\ell_1$ ball, and $\|\cdot\|$ for the Euclidean norm on vectors and the induced operator norm on matrices. The notation $\Ot(\cdot)$ hides only logarithmic factors in $d$ and $T$.

At each round $t \in \{1,\dots,T\}$:
\begin{enumerate}
\item An adaptive adversary selects a convex loss function $\ell_t : \K \to [0,1]$ before the learner draws its action.
\item The learner selects an action $a_t \in \K$, incurs loss $\ell_t(a_t)$, and observes only the scalar feedback $o_t = \ell_t(a_t) + \nu_t$.
\end{enumerate}
Let $\F_t$ denote the $\sigma$-algebra generated by the learner's random draws, actions, and observations through round $t$, together with any adversary randomization and preprocessing randomness in $\F_0$. For each interior point $x \in \mathrm{int}(\K)$, $\ell_t(x)$ is $\F_{t-1}$-measurable, and the learner's fresh random draw $U_t$ is independent of $\F_{t-1}$. Write $\E_t[\cdot] = \E[\cdot \mid \F_{t-1}]$ and $\E_t[\cdot \mid U_t] = \E[\cdot \mid \F_{t-1}, U_t]$. The observation noise $\nu_t$ may depend on the query and satisfies the conditionally centered subgaussian assumption
\begin{equation}\label{eq:noise}
\E_t[\nu_t \mid U_t] = 0, \qquad \E_t[\exp(\nu_t^2) \mid U_t] \le 2.
\end{equation}
The learner's performance is measured by the cumulative regret
\[
\reg_T = \sum_{t=1}^T \ell_t(a_t) - \inf_{u \in \K} \sum_{t=1}^T \ell_t(u).
\]
Because our algorithms query interior points where finite convex functions are continuous, moving any comparator a fraction $\alpha$ toward an interior point increases its loss by at most $\alpha$, so the infimum over $\K$ coincides with the infimum over a countable dense subset of $\mathrm{int}(\K)$. Let $Q_\delta(\K) = \inf_{\mathcal{A}} \sup \inf \{b : \Prb(\reg_T \le b) \ge 1 - \delta\}$ denote the minimax regret at confidence $1 - \delta$. For $\kappa \ge 1$, define the class of $\kappa$-well-conditioned convex bodies and its worst-case minimax regret:
\[
\C_\kappa = \{\K : \B \subseteq \K \subseteq \kappa \B\}, \qquad Q_\delta(\C_\kappa) = \sup_{\K \in \C_\kappa} Q_\delta(\K).
\]
An invertible affine transformation preserves convexity, observations, and regret; hence any guarantee for $\C_\kappa$ applies whenever concentric ellipsoids differing by a dilation factor $\kappa$ sandwich the domain. We charge unit cost for scalar arithmetic, comparisons, elementary functions, and Gaussian draws, measure storage in real words, and report geometric oracle queries separately.

\section{One-Point Gradient Descent and Minimax Optimality}

In this section, we present an improved high-probability analysis of the one-point gradient method of \citet{flaxman2005online} without Lipschitz assumptions and establish matching minimax lower bounds.

\subsection{Algorithm and Regret Bound}

For $\K \in \C_\kappa$, any point in $(1-r)\K$ serves as the center of a feasible Euclidean ball of radius $r$. To accommodate boundary comparators without a Lipschitz assumption, we contract the center set slightly further by an additional margin $r/d$. Set
\[
r = \sqrt{\kappa}\left(\frac{dk}{T}\right)^{1/4}.
\]
If $r \ge 1/4$, the learner plays the origin $a_t = 0$ for all $t$. Otherwise, set $\alpha = 1 - r - r/d$ and $x_1 = 0$. At each round $t = 1,\dots,T$, draw $V_t$ uniformly from the unit sphere $\mathbb{S}^{d-1}$, play $a_t$, receive $o_t$, and update:
\begin{equation}\label{eq:ogd_update}
a_t = \alpha x_t + r V_t, \qquad x_{t+1} = \proj_\K\!\left(x_t - \frac{\kappa}{\sqrt{T}} o_t V_t\right).
\end{equation}
Equivalently, the center $\alpha x_t$ executes projected gradient descent on $\alpha \K$ using the classical one-point gradient estimator $g_t = (d/r) o_t V_t$ with step size $\alpha \kappa r / (d\sqrt{T})$. The extra contraction margin $r/d$ compensates for the discrepancy between sampling on the sphere of radius $r$ and averaging over the enclosed ball.

\begin{theorem}[One-Point Gradient Descent]\label{thm:ogd}
Under \eqref{eq:noise}, the update \eqref{eq:ogd_update} on any $\K \in \C_\kappa$ satisfies, with probability at least $1 - \delta$,
\begin{equation}\label{eq:ogd_bound}
\reg_T \le C \min\left\{T,\; \sqrt{\kappa}(dk)^{1/4} T^{3/4}\right\}
\end{equation}
for a universal constant $C > 0$. Excluding one Euclidean projection onto $\K$, each round requires $\Ocal(d)$ arithmetic operations and $\Ocal(d)$ space.
\end{theorem}

\begin{remark}[Comparison with Classical Analyses]
On the Euclidean unit ball with exact feedback and oblivious losses, \citet{flaxman2005online} proved expected regret bounds of $\Ocal(d^{1/3}T^{5/6})$ for bounded convex losses and $\Ocal(\sqrt{d(1+G)}T^{3/4})$ for $G$-Lipschitz losses. For $\kappa = 1$ and $s = \Ocal(d)$, Theorem~\ref{thm:ogd} achieves $\Ocal(\sqrt{d}T^{3/4})$ with high probability under noisy feedback and adaptive losses, matching the Lipschitz rate for constant $G$ without assuming Lipschitz continuity.
\end{remark}

For the parameters in \eqref{eq:ogd_update}, the bound \eqref{eq:ogd_bound} is tight on every body $\K \in \C_\kappa$: even under exact feedback, a fixed affine loss forces $\reg_T \ge \min\{T, rT\}/4$ with probability at least $1 - \delta$ (Appendix~\ref{app:ogd}). We next characterize when this limitation is information-theoretically unavoidable for all algorithms.

\subsection{Matching Lower Bounds}

To separate the role of domain geometry from non-stationarity, we prove lower bounds that hold simultaneously in two settings: (i) a single fixed convex loss with i.i.d.\ Gaussian observation noise, and (ii) an oblivious sequence of convex losses with exact feedback and a common minimizer.

\begin{theorem}[Minimax Lower Bounds on Convex Bodies]\label{thm:lower}
Let $d, T \ge 1$ be integers and $s = \log(1/\delta) \ge \log 2$. On each domain below, for any learner there exist losses such that the corresponding bound holds with probability strictly greater than $\delta$, for a universal constant $c > 0$:
\begin{enumerate}
\item[(a)] For $1 \le \kappa \le \sqrt{d}$, on $\K_\kappa = \kappa \B \cap \sqrt{d}\,\B_1^d$,
\[
\reg_T \ge c \min\left\{T,\; \sqrt{\kappa}(ds)^{1/4} T^{3/4},\; d\sqrt{sT}\right\}.
\]
Moreover, no invertible affine transformation maps $\K_\kappa$ into $\C_\rho$ for any $\rho < \kappa$.
\item[(b)] On every convex body $\K$ containing $x_0 + r_0 \B$ with $r_0 > 0$,
\[
\reg_T \ge c \min\left\{T,\; (ds)^{1/4} T^{3/4},\; d\sqrt{sT}\right\}.
\]
\end{enumerate}
Each bound holds separately for a fixed loss with i.i.d.\ $\mathcal{N}(0, 1/4)$ noise and for an oblivious sequence with exact feedback and a common minimizer on $\K$. The losses take values in $[1/4, 3/4]$ on $\K$ and are convex and $1/(4r_0)$-Lipschitz on $\R^d$, with $r_0 = 1$ in part~(a).
\end{theorem}

\begin{remark}[Optimality Regime of One-Point Gradient Descent]
For $s \ge d$, we have $k = d + s \le 2s$. Since $\K_\kappa \in \C_\kappa$, combining Theorems~\ref{thm:ogd} and~\ref{thm:lower}(a) yields, for $1 \le \kappa \le \sqrt{d}$,
\begin{equation}\label{eq:minimax_ogd}
Q_\delta(\C_\kappa) \asymp \min\left\{T,\; \sqrt{\kappa}(ds)^{1/4} T^{3/4}\right\} \qquad \text{whenever } T \le \frac{d^3 s}{\kappa^2}.
\end{equation}
Thus, the factor $\sqrt{\kappa}$ cannot be removed uniformly over $\C_\kappa$. At $\kappa = 1$ (the Euclidean ball), one-point gradient descent is minimax optimal up to $T = d^3 s$ in $\Ocal(d)$ time per round. At $\kappa = \sqrt{d}$ (the scaled $\ell_1$ ball $\sqrt{d}\,\B_1^d$), linear regret is unavoidable up to $T = d^2 s$. For example, when $T = d^3$ and $\delta = e^{-d}$, the minimax regret is $\Theta(d^{11/4})$ on $\B$ but $\Theta(d^3)$ on $\sqrt{d}\,\B_1^d$.
\end{remark}

\begin{remark}[Easiest Convex Body]
For $s \ge d$ and $T \le d^3 s$, combining Theorem~\ref{thm:lower}(b) with Theorem~\ref{thm:ogd} on $\B$ yields
\[
\inf_{\K} Q_\delta(\K) \asymp Q_\delta(\B) \asymp \min\left\{T,\; (ds)^{1/4} T^{3/4}\right\},
\]
where the infimum is over all $d$-dimensional convex bodies. For $T \ge d^3 s$, Theorem~\ref{thm:lower}(b) gives $\Omega(d\sqrt{sT})$ on every convex body, removing the logarithmic factors and parameter restrictions of \citet[Theorem~1.4(ii)]{mt}.
\end{remark}

\section{An Efficient Second-Order Method}

When $T > d^3 s / \kappa^2$, the lower bound grows as $d\sqrt{sT}$ while one-point gradient descent remains limited by $T^{3/4}$. Fixed-radius spherical perturbations cannot distinguish curvature from constant offsets: the functions $f(x) = r^2$ and $g(x) = \|x\|^2$ coincide on the sphere of radius $r$. To adapt exploration radii to local curvature without solving constrained quadratic programs, we introduce a projection-free second-order algorithm using bounded random-length perturbations.

\subsection{The Algorithm}

Each epoch initializes an affine sampling map $x(w) = \mu + B w$ with $\mu = 0$ and $B = I$, where $\mu$ is the current center and $B$ shapes the exploration ellipsoid. At each round, we draw a bounded perturbation $z \in \R^d$ from the first $d$ coordinates of a uniform vector on $\sqrt{3d}\,\mathbb{S}^{3d-1}$, which satisfies $\E[z] = 0$, $\E[z z^\top] = I$, and $\|z\| \le \sqrt{3d}$. We form the candidate query $X = \mu + \sigma B z$, where $\sigma > 0$ sets the initial scale.

\paragraph{Curvature Estimation and Direct Updates.}
Given a scalar response $Y$ at $X$, we estimate the gradient via $Y z$ and the curvature via $Y S(z)$, where
\begin{equation}\label{eq:stein_matrix}
S(z) = z z^\top - c(z) I, \qquad c(z) = \frac{3d - \|z\|^2}{2d}.
\end{equation}
Because $\E[c(z)] = 1$ and the density $\rho$ of $z$ satisfies the Stein identity $-\nabla(c\rho) = z\rho$, the matrix $\E_t[Y S(z)]$ is positive semidefinite for any convex loss. Setting $\alpha = \eta Y$, we update the center and sampling matrix directly without matrix inversion or factorization:
\begin{equation}\label{eq:direct_update}
\mu^+ = \mu - \alpha B z, \qquad B^+ = \big(1 + \alpha \lambda c(z)\big) B - \alpha \lambda (B z) z^\top.
\end{equation}
Reusing the matrix-vector product $B z$ executes \eqref{eq:direct_update} in $\Ocal(d^2)$ arithmetic operations. In terms of the affine map $x(w) = \mu + B w$, the update \eqref{eq:direct_update} is simply composition with the affine transformation $T_z$:
\begin{equation}\label{eq:map_comp}
x^+ = x \circ T_z, \qquad T_z(w) = w - \alpha\big(z + \lambda S(z) w\big).
\end{equation}

\paragraph{Radial Extension and Affine Restart Score.}
Since $\mu$ is unconstrained, $X$ may lie outside $\K$. Assuming $0 \in \mathrm{int}(\K)$, let $\pi_\K(x) = \inf\{q > 0 : x \in q\K\}$ denote the Minkowski gauge of $\K$. For $0 < \epsilon < 1/2$, set $\K_\epsilon = (1-\epsilon)\K$ and define
\[
p(x) = \max\left\{1,\; \frac{\pi_\K(x)}{1-\epsilon}\right\}, \qquad V(x) = \frac{2(p(x)-1)}{\epsilon}.
\]
The learner plays the feasible action $a_t = X / p(X) \in \K_\epsilon$, observes $o_t$, and computes the normalized extended response
\[
Y = \frac{p(X) o_t + V(X)}{1 + V(\mu)}.
\]
The numerator is an unbiased estimate of the radial extension at $X$ \citep{fokkema2024onmbandit}, while the denominator stabilizes the scale when $\mu$ moves outside $\K$.

To determine when accumulated curvature requires a restart, we maintain an affine score $r(w) = r_0 + g_r^\top w$ initialized to $r(w) = 0$. On each round, we add $-\alpha z^\top w$ to $r(w)$ and compose $r$ with $T_z$, preserving the score of every point $x(w)$ under the coordinate change. Updating the scalar $r_0$ and vector $g_r$ requires only $\Ocal(d)$ operations. Whenever the new center satisfies $r(0) \ge 16$, the algorithm resets $x(w) = w$ and $r(w) = 0$.

\paragraph{Domain Normalization and Parameters.}
We normalize the domain so that $\kappa^{-1}\B \subseteq \K \subseteq \B$, with a known asymmetry constant $a_* \in [1, \kappa]$ satisfying $-\K \subseteq a_* \K$. Write $n = T/k$ and $H = \log(e + n)$. We consider two normalizations:
\begin{enumerate}
\item \emph{Well-conditioned body ($\K \in \C_\kappa$, $\kappa \le \sqrt{d}$):} Rescale the domain by $1/\kappa$ and set
\[
\omega = \kappa, \qquad h = \min\left\{d,\; \log\!\left(e + \frac{a_* n}{\kappa^2 d}\right)\right\}.
\]
The choice $a_* = \kappa$ is always valid, and $a_* = 1$ holds whenever $\K = -\K$.
\item \emph{Arbitrary convex body:} Using the preprocessing of \citet[Proposition~13]{bakhtiari2026adversarial}, construct an affine image $J$ with $\B \subseteq J \subseteq 2d\B$ and $\E[\pi_J(U)] \le C\sqrt{\log(ed)/d}$ for $U \sim \Unif(\mathbb{S}^{d-1})$. Verify invertibility and $\pm e_i \in J$ for all $i$; if either check fails, play the given interior point $x_0$ throughout. Otherwise, set $\K = J/(2d)$, $a_* = \kappa = 2d$, $h = \min\{d, H\}$, and $\omega = \sqrt{dh}$. On success, $\pi_\K = 2d\pi_J$ satisfies
\begin{equation}\label{eq:avg_gauge}
\E[\pi_\K(U)] \le C\sqrt{d\log(ed)}.
\end{equation}
\end{enumerate}
In either case, define
\begin{equation}\label{eq:aux_params}
x_* = \left(\frac{\omega^2 n}{d^3 h^2}\right)^{1/4}, \qquad D = d\log(1 + x_*), \qquad L = \log(e + x_*^4),
\end{equation}
and, for a sufficiently small universal constant $\tau > 0$, set
\begin{equation}\label{eq:alg_params}
\eta = \frac{\tau}{\sqrt{kT}}, \qquad \lambda = \frac{\tau}{\sqrt{h}}, \qquad \sigma = \frac{\tau^2}{D\sqrt{h}}, \qquad \epsilon = \frac{1}{\eta \sigma T}.
\end{equation}
The full procedure is summarized in Algorithm~\ref{alg:second_order}.

\begin{algorithm}[t]
\caption{Projection-Free Second-Order Method for One-Point BCO}
\label{alg:second_order}
\begin{algorithmic}[1]
\STATE Set $\eta, \lambda, \sigma, \epsilon$ by \eqref{eq:alg_params} for the normalized body $\K$ and parameters $d, T, \delta$.
\STATE If $\epsilon \ge 1/2$, play $a_t = 0$ for all $t = 1,\dots,T$ and stop.
\STATE Initialize $x(w) = w$ (i.e., $\mu = 0, B = I$) and $r(w) = 0$.
\FOR{$t = 1,\dots,T$}
    \STATE Draw $z$ from the first $d$ coordinates of $\Unif(\sqrt{3d}\,\mathbb{S}^{3d-1})$.
    \STATE Set $\mu = x(0)$ and $X = x(\sigma z)$.
    \STATE Play $a_t = X / p(X)$ and observe $o_t$.
    \STATE Compute $\alpha \leftarrow \eta (p(X) o_t + V(X)) / (1 + V(\mu))$.
    \STATE Update $r(w) \leftarrow r(w) - \alpha z^\top w$.
    \STATE Update $(x, r) \leftarrow (x \circ T_z,\, r \circ T_z)$ via \eqref{eq:direct_update}--\eqref{eq:map_comp}.
    \STATE If $r(0) \ge 16$, reinitialize $x(w) = w$ and $r(w) = 0$.
\ENDFOR
\end{algorithmic}
\end{algorithm}

\subsection{Regret and Computational Complexity}

\begin{theorem}[Second-Order Method]\label{thm:second_order}
Suppose $\kappa^{-1}\B \subseteq \K \subseteq \B$ and choose $(\omega, h)$ either with $\kappa \le \sqrt{d}$ and $-\K \subseteq a_* \K$ ($1 \le a_* \le \kappa$), or with $\kappa = 2d$ under \eqref{eq:avg_gauge}. Under \eqref{eq:noise}, Algorithm~\ref{alg:second_order} satisfies, with probability at least $1 - \delta$,
\begin{equation}\label{eq:second_order_bound}
\reg_T \le C \min\left\{T,\; \sqrt{\omega}(dk)^{1/4} T^{3/4},\; d L \sqrt{hkT}\right\}
\end{equation}
for a universal constant $C > 0$. Each round uses one loss observation, at most two gauge evaluations, and $\Ocal(d^2)$ arithmetic operations. Excluding the gauge oracle, the algorithm stores $\Ocal(d^2)$ real numbers.
\end{theorem}

\begin{remark}[Effect of Domain Geometry and Symmetry]
For $\K \in \C_\kappa$ with $\kappa \le \sqrt{d}$, the first normalization retains the $\sqrt{\kappa}(dk)^{1/4}T^{3/4}$ bound of Theorem~\ref{thm:ogd} at every horizon and improves upon it once $T > k d^3 h^2 L^4 / \kappa^2$ (Table~\ref{tab:minimax}). When $\K$ is symmetric ($\K = -\K$) with $\kappa = \sqrt{d}$, such as the scaled $\ell_1$ ball, setting $a_* = 1$ and $q = T/(k d^2)$ yields $h = \min\{d, \log(e+q)\}$ and $\reg_T \le C \min\{T, d\sqrt{kT}\log^{3/2}(e+q)\}$. For $s \ge d$ and $q \ge 1$, the ratio between upper and lower bounds on $\sqrt{d}\,\B_1^d$ is at most $\Ocal(\log^{3/2}(e+q))$.
\end{remark}

\begin{remark}[Arbitrary Convex Bodies]
Suppose $x_0 + r_0 \B \subseteq \K_{\mathrm{orig}} \subseteq x_0 + R_0 \B$ with known $x_0, r_0, R_0$ and a separation oracle. The preprocessing stage runs in time polynomial in $d$, $\log(R_0/r_0)$, and $s$. Allocating failure probability $\delta/2$ to preprocessing and $\delta/2$ to Algorithm~\ref{alg:second_order}, a union bound yields, with probability at least $1 - \delta$,
\begin{equation}\label{eq:arbitrary_bound}
\reg_T \le C \min\left\{T,\; d\sqrt{hkT}\log\!\left(e + \frac{n}{d^2 h}\right)\right\}.
\end{equation}
For $s \ge d$, \eqref{eq:arbitrary_bound} matches Theorem~\ref{thm:lower}(b) up to logarithmic factors on every convex body for $T \ge d^3 s$, and matches Theorem~\ref{thm:lower}(a) with $\kappa = \sqrt{d}$ in the worst case over all bodies at every horizon.
\end{remark}

\begin{table}[t]
\centering
\caption{Minimax regret over $\C_\kappa$ for $s \ge d$ and $1 \le \kappa \le \sqrt{d}$ (omitting universal constants). Lower bounds hold on $\K_\kappa$; upper bounds hold on every $\K \in \C_\kappa$ with $a_* = \omega = \kappa$.}
\label{tab:minimax}
\begin{tabular}{@{}lll@{}}
\toprule
Horizon Regime & Lower Bound (Theorem~\ref{thm:lower}) & Upper Bound (Theorems~\ref{thm:ogd} \& \ref{thm:second_order}) \\
\midrule
$T \le \kappa^2 d s$ & $T$ & $T$ \\
$\kappa^2 d s < T \le d^3 s / \kappa^2$ & $\sqrt{\kappa}(ds)^{1/4} T^{3/4}$ & $\sqrt{\kappa}(ds)^{1/4} T^{3/4}$ \\
$T > d^3 s / \kappa^2$ & $d\sqrt{sT}$ & $d\sqrt{sT}\sqrt{h} L$ \\
\bottomrule
\end{tabular}
\end{table}

\subsection{Comparison with Existing Methods and Implementation Issues}

Table~\ref{tab:comparison} compares high-probability guarantees against adaptive adversaries on general convex bodies. At fixed confidence, \eqref{eq:arbitrary_bound} reduces the logarithmic factor from at least $\log^5(edT)$ in Smooth ONS \citep{bakhtiari2026adversarial} to $\log^{3/2}(edT)$ while preserving the $d^{3/2}\sqrt{T}$ dependence; for fixed $d$, $h \le d$ yields $\Ocal(\sqrt{T}\log T)$.

\begin{table}[t]
\centering
\caption{High-probability regret bounds and per-round work on general convex bodies (omitting universal constants, the cap $T$, and one-time preprocessing). Here $L_0 = \log(edT)$, $L_\delta = \log(edT/\delta)$, $u_\delta = \log(2/\delta)$, $h = \min\{d, H\}$, and $L_g = \log(e + n/(d^2 h))$.}
\label{tab:comparison}
\resizebox{\linewidth}{!}{
\begin{tabular}{@{}lll@{}}
\toprule
Method & Regret Bound & Work per Round \\
\midrule
Smooth ONS \citep{bakhtiari2026adversarial} & $d^{3/2}\sqrt{T\log(ed)}\, L_\delta^5$ & Gauge and two constrained QPs \\
Weak membership \citep{mt} & $d\sqrt{T}\, L_0^{9/2}(\sqrt{d L_0} + \sqrt{u_\delta})$ & Poly bit cost and weak membership \\
\midrule
One-point gradient (Theorem~\ref{thm:ogd}) & $\sqrt{\kappa}(dk)^{1/4} T^{3/4}$ & $\Ocal(d)$ and one Euclidean projection \\
Second-order method (Theorem~\ref{thm:second_order}) & $d L_g \sqrt{hkT}$ & $\Ocal(d^2)$ and two gauge evaluations \\
\bottomrule
\end{tabular}
}
\end{table}

Algorithm~\ref{alg:second_order} replaces the two constrained quadratic optimizations of Smooth ONS with the direct update \eqref{eq:direct_update} and the scalar test $r(0) \ge 16$, addressing the open question of removing center projection \citep[Exercise~10.21]{lattimore2026banditbook}. Our complexity bound assumes an exact gauge oracle locating the boundary along a ray from the preimage of the origin. For a polytope $\K = \{x : a_j^\top x \le b_j,\, 1 \le j \le N\}$ with $b_j > 0$, evaluating $\pi_\K(x) = \max_j (a_j^\top x / b_j)$ costs $\Ocal(Nd)$ operations; on the Euclidean unit ball, both gauge calls cost $\Ocal(d)$.

\section{Conclusion}

We have established that for $s \ge d$ and $1 \le \kappa \le \sqrt{d}$, the classical one-point gradient method is minimax optimal over $\C_\kappa$ up to $T = d^3 s / \kappa^2$, without requiring Lipschitz continuity. In this regime, the Euclidean ball achieves the smallest minimax regret among all convex bodies up to universal constants. For longer horizons $T \ge d^3 s$, the minimax rate is $d\sqrt{sT}$ up to logarithmic factors on every convex body, and our projection-free second-order method attains this guarantee using $\Ocal(d^2)$ arithmetic operations and two gauge evaluations per round. Characterizing the intermediate horizon regime on individual domains and determining the optimality range of one-point gradient descent when $s < d$ remain open problems.

\acks{We used OpenAI's GPT and Codex to assist in developing the algorithms and proofs, checking mathematical arguments, reviewing the literature, and editing the manuscript. We also used Gemini for literature searches and editing.}

\vskip 0.2in
\bibliography{ref}

\appendix

\section{Proof of Theorem~\ref{thm:ogd}}\label{app:ogd}

Assume $r < 1/4$, since otherwise $\reg_T \le T \le 4 r T$. Because $\alpha \K + (r + r/d)\B \subseteq \alpha \K + (1-\alpha)\K = \K$, every sampling ball of radius $r$ has interior margin at least $r/d$ inside $\K$. Normalizing a standard Gaussian vector produces $V_t$ almost surely in $\Ocal(d)$ time and space.

\paragraph{Step 1: Bounding the played loss and linear term jointly.}
Fix $u \in \K$ and suppress the round index $t$. Let $b = \alpha(u - x)$, draw $U \sim \Unif(\B)$, and set $X = \alpha x + r U$. Apply the divergence theorem \citep[Lemma~1]{flaxman2005online} to the vector field $y \mapsto \ell(\alpha x + r y)(y/d + b/r)$, which is Lipschitz on $\B$ by the interior margin $r/d$. Since the outward unit normal at $V \in \mathbb{S}^{d-1}$ is $V$ and the surface area of $\mathbb{S}^{d-1}$ is $d$ times the volume of $\B$, using $\E_t[(o_t - \ell_t(a_t)) V_t] = 0$ yields
\begin{align}
\E_t[\ell(a_t) + g_t^\top b]
&= \E_U\!\left[\ell(X) + \nabla \ell(X)^\top \!\left(b + \frac{r}{d} U\right)\right] \nonumber \\
&\le \E_U\!\left[\ell(\alpha u + (1-\alpha) U)\right] \le \alpha \ell(u) + 1 - \alpha, \label{eq:ogd_div}
\end{align}
where the first inequality uses convexity at $X + b + (r/d)U = \alpha u + (1-\alpha)U$, and the second uses $\ell \in [0,1]$.

Set $z_t = o_t V_t$, $\beta = \kappa / \sqrt{T}$, and $c = \alpha d / r$. Summing the standard projected gradient inequality \citep[Eq.~(3.2)]{hazan2026oco} with step size $\beta$, gradients $z_t$, and $x_1 = 0$ gives
\[
\sum_{t=1}^T z_t^\top (x_t - u) \le \frac{\kappa^2}{2\beta} + \frac{\beta}{2}\sum_{t=1}^T o_t^2.
\]
Define $Z_t(w) = \ell_t(a_t) + c\big[z_t^\top (w - x_t) + \frac{\beta}{2} o_t^2\big]$ and the affine martingale $D(w) = \sum_{t=1}^T (Z_t(w) - \E_t[Z_t(w)])$. Since $c z_t^\top (u - x_t) = g_t^\top b$, combining the projection inequality with \eqref{eq:ogd_div} yields
\begin{equation}\label{eq:ogd_decomp}
\sum_{t=1}^T \big[\ell_t(a_t) - \ell_t(u)\big] \le (1-\alpha) T + \frac{c}{2}\!\left(\frac{\kappa^2}{\beta} + \beta \sum_{t=1}^T \E_t[o_t^2]\right) + D(u).
\end{equation}

\paragraph{Step 2: Uniform concentration over comparators.}
For any nonnegative convex function $F$ on the unit ball in $\R^m$, Jensen's inequality on the ball of radius $1/2$ centered at $v/2$ gives
\begin{equation}\label{eq:averaging}
\sup_{\|v\| \le 1} F(v/2) \le 2^m \E[F(U)], \qquad U \sim \Unif(\B).
\end{equation}
Fix $\|w\| \le 2\kappa$. Conditioned on $\F_{t-1}$, $o_t$ and $V_t^\top(w - x_t)$ have subgaussian norms $\Ocal(1)$ and $\Ocal(\kappa/\sqrt{d})$, respectively, so their product has subexponential norm $\Ocal(\kappa/\sqrt{d})$ \citep{vershynin2026high}. By \eqref{eq:noise} and $\beta \le \kappa/\sqrt{d}$, the same bound holds for $\beta o_t^2$. Hence $Z_t(w)$ has conditional subexponential norm $\Ocal(B)$ with $B = \kappa\sqrt{d}/r$. Iterating the subexponential MGF bound gives $\E[e^{\theta D(w)}] \le e^{C T \theta^2 B^2}$ for $|\theta| \le c_1 / B$.

Applying \eqref{eq:averaging} pathwise to the convex function $F(v) = e^{\theta D(2\kappa v)}$ yields $\E[\exp(\theta \sup_{u \in \K} D(u))] \le 2^d e^{C T \theta^2 B^2}$ for $0 < \theta \le c_1/B$. Since $r < 1/4$ implies $T \ge k$, Markov's inequality with $\theta = c_1 \sqrt{k/T} / B$ gives $\sup_{u \in \K} D(u) \le C B \sqrt{kT}$ with probability at least $1 - \delta$. Substituting $\E_t[o_t^2] = \Ocal(1)$ into \eqref{eq:ogd_decomp} yields
\[
\reg_T \le C\!\left(r T + \frac{\kappa\sqrt{dkT}}{r}\right).
\]
Our choice $r = \sqrt{\kappa}(dk/T)^{1/4}$ balances the two terms, proving \eqref{eq:ogd_bound}.

\paragraph{Tightness of the contraction.}
Choose $M v \in \K$ of maximum Euclidean norm with $\|v\| = 1$ and $M \ge 1$. The affine loss $\ell(x) = (1 - v^\top x / M)/2 \in [0,1]$ vanishes at $Mv$. If $r \ge 1/4$, playing $0$ incurs regret $T/2$. Otherwise, $v^\top x_t \le M$ implies
\[
\reg_T \ge \frac{r}{2}\!\left((1 + 1/d) T - \frac{1}{M}\sum_{t=1}^T v^\top V_t\right).
\]
By Hoeffding's inequality \citep[Eq.~(5.8)]{lattimore2020bandit}, $\sum_{t=1}^T v^\top V_t > T/2$ with probability at most $e^{-T/8} < \delta$ (since $T > 256 \kappa^2 d k$), yielding $\reg_T \ge \min\{T, rT\}/4$ with probability at least $1 - \delta$.

\section{Proof of Theorem~\ref{thm:lower}}\label{app:lower}

Both parts rely on constructing a random convex function $F_\theta : \R^d \to \R$ that is $1/(2r_0)$-Lipschitz on $\R^d$, takes values in $[0,1]$ on $\K$, and attains minimum zero on $\K$. We first show that if there exists $a > 0$ such that
\begin{equation}\label{eq:lower_cond}
T \sup_{x \in \K} \Var_\theta(F_\theta(x)) \le \frac{s}{16}, \qquad \inf_{x \in \K} \E_\theta\!\left[\min\left\{1,\; \frac{F_\theta(x)}{a}\right\}\right] \ge \frac{3}{4},
\end{equation}
then regret $\Omega(aT)$ is unavoidable in both feedback models.

\paragraph{Step 1: Unified reduction for both feedback models.}
Let $S(v) = (1 + e^{-v})^{-1}$, $\phi(u) = -\log(1 - u/2)$, and $h_z(u) = S(z + \phi(u)) = (1 + e^{-z}(1 - u/2))^{-1}$ for $u \le 1$. Both $\phi$ and $h_z$ are increasing, convex, and $1$-Lipschitz on $(-\infty, 1]$; extend them linearly by their tangent at $1$. Draw $\theta$, the learner's seed $R$, and i.i.d.\ standard Gaussians $Z_1,\dots,Z_T$ independently before play. Set $F = \overline{F} := \E_\theta[F_\theta]$ in the reference experiment ($P_0$) and $F = F_\theta$ in the true experiment ($P_1$). With $Y_t = Z_t + \phi(F(x_t))$, define:
\begin{itemize}
\item \emph{Fixed noisy loss:} $\ell_t(x) = \frac{1}{4} + \frac{1}{2}\phi(F(x))$, $o_t = \frac{1}{4} + \frac{1}{2} Y_t$ (noise $Z_t/2 \sim \mathcal{N}(0, 1/4)$).
\item \emph{Exact feedback:} $\ell_t(x) = \frac{1}{4} + \frac{1}{2} h_{Z_t}(F(x))$, $o_t = \frac{1}{4} + \frac{1}{2} S(Y_t)$.
\end{itemize}
Since $u/2 \le \phi(u) \le \log 2$ on $[0,1]$, all losses lie in $[1/4, 3/4]$ on $\K$, are convex and $1/(4r_0)$-Lipschitz on $\R^d$, and share the minimizer of $F$. By the KL chain rule \citep{lattimore2020bandit} and $1$-Lipschitzness of $\phi$,
\[
\KL(P_0 \| P_1) = \frac{1}{2}\E_0\!\left[\sum_{t=1}^T \big(\phi(\overline{F}(x_t)) - \phi(F_\theta(x_t))\big)^2\right] \le \frac{1}{2}\E_0\!\left[\sum_{t=1}^T \Var_\theta(F_\theta(x_t))\right] \le \frac{s}{32}.
\]
Let $I_t = \1\{|Y_t| \le 4\}$, $g_t = \min\{1, F_\theta(x_t)/a\}$, and $E = \{\sum_{t=1}^T I_t g_t \ge T/16\}$. Since $I_t \ge \1\{|Z_t| \le 3\}$ and $Z_t$ is independent of $(\theta, x_t)$, \eqref{eq:lower_cond} gives $\E_0[\sum_{t=1}^T I_t g_t] \ge \frac{8}{9} \cdot \frac{3}{4} T = \frac{2}{3} T$, so $P_0(E) \ge 29/45$. If $P_1(E) \le e^{-s}$, applying Jensen's inequality to $\E_0[e^{s \1_E} \frac{dP_1}{dP_0}]$ yields
\[
\KL(P_0 \| P_1) \ge s P_0(E) - \log \E_1[e^{s \1_E}] \ge \frac{29}{45} s - \log(2 - e^{-s}) > \frac{s}{32}
\]
for all $s \ge \log 2$, a contradiction. Thus $P_1(E) > e^{-s} = \delta$. On $E$, for each counted round we have $Y_t, Z_t \in [-5, 5]$, so the loss gap is at least $\rho_* F_\theta(x_t)/4$ where $\rho_* = \min_{[-5,5]} S' > 0$. Hence $\reg_T \ge \rho_* a T / 64$ on $E$, and averaging fixes a suitable $\theta$ (or $(\theta, Z_{1:T})$).

\paragraph{Step 2: Scale selection and hidden-pair construction.}
Set $\xi = \kappa$ in part~(a) and $\xi = 1$ in part~(b), and define
\[
\zeta = \min\left\{1,\; \sqrt{\xi}\left(\frac{ds}{T}\right)^{1/4},\; d\sqrt{\frac{s}{T}}\right\}, \qquad m = \min\left\{d,\; \frac{\xi^2}{\zeta^2}\right\}, \qquad a = \frac{\zeta}{256},
\]
so $T \zeta^2 \le d m s$. For $d < 32$, projecting $\K$ onto a line and mapping the interval affinely to $[-1,1]$ gives a $(1/r_0)$-Lipschitz map $t(x)$; taking $F_\theta(x) = 2a |t(x) - \theta|$ with $\theta \sim \Unif[-1,1]$ satisfies \eqref{eq:lower_cond}.

For $d \ge 32$, draw $i, j$ independently and uniformly from $\{1,\dots,b\}$. For $1 \le v \le \sqrt{b}$ and $y \in \R^b$, write $y_l^\pm = \max\{\pm y_l, 0\}$ and define
\[
M(y) = \max\left\{4v\|y^-\|,\; \frac{v\|y\|_1}{\sqrt{b}} - 1\right\}, \qquad f_{ij}(y) = \max\{1 - 2y_i,\; 1 - 2y_j,\; M(y)\}.
\]
Then $f_{ij}$ is convex, $4v$-Lipschitz, nonnegative, and vanishes at $(e_i + e_j)/2$. Comparing $f = f_{ij}(y)$ with $Q = \max\{1, M(y)\}$ gives $(Q - f)_+^2 \le 4 y_i^+ y_j^+ \1\{\|y\|_1 < 2\sqrt{b}/v\}$ and $(f - Q)_+^2 \le 4[(y_i^-)^2 + (y_j^-)^2]\1\{\|y^-\| < 1/(2v)\}$. Averaging over $(i,j)$ yields
\begin{equation}\label{eq:pair_var}
\Var_{ij}(f_{ij}(y)) \le \E_{ij}[(f - Q)^2] \le \frac{18}{b v^2}, \qquad \E_{ij}[(1 - f_{ij}(y))_+] \le \frac{4}{v\sqrt{b}}.
\end{equation}

\paragraph{Part (a).}
Clearly $\B \subseteq \K_\kappa \subseteq \kappa \B$. If $c + A\B \subseteq \K_\kappa \subseteq c + \rho A\B$, comparing widths along sign vectors $w \in \{\pm 1\}^d$ gives $\|A^\top w\| \le \sqrt{d}$; averaging over $w$ gives $\sum_{l=1}^d \|A^\top e_l\|^2 \le d$, so $\|A^\top e_l\| \le 1$ for some $l$. Since $\pm \kappa e_l \in \K_\kappa$, we obtain $\kappa \le \rho \|A^\top e_l\| \le \rho$.

For $d \ge 32$, set $b = \min\{d, \lceil 16\kappa^2/\zeta^2 \rceil\}$, $p = \lfloor d/b \rfloor$, and $v = \sqrt{b}$. Define the convex $2$-Lipschitz (in $\ell_1$) extension $h_{ij}(y) = f_{ij}(y^+) + 2\|y^-\|_1$. Partitioning coordinates into $p$ disjoint blocks $x_l$ of size $b$ with independent pairs $\theta_l$, set
\[
F_\theta(x) = \frac{a}{p}\sum_{l=1}^p h_{\theta_l}\!\left(\frac{\sqrt{p}}{\kappa} x_l\right).
\]
The scaled pair midpoints lie in $\K_\kappa$ and give $F_\theta = 0$. Moreover, $\Lip(F_\theta) \le 2a\sqrt{b}/\kappa < 1/2$, $F_\theta < 1$ on $\K_\kappa$, and \eqref{eq:pair_var} yields $\Var_\theta(F_\theta(x)) \le \frac{18 a^2}{p b^2} \le \frac{36 a^2}{dm}$ and $\E_\theta[(1 - F_\theta(x)/a)_+] \le 4/b \le 1/4$, verifying \eqref{eq:lower_cond}.

\paragraph{Part (b).}
For $d \ge 32$, set $b = \lfloor d/2 \rfloor$ and let $L$ map the minimum-volume enclosing ellipsoid of $\K$ to $\B$. By \citet[Eq.~(14)]{youssef2014restricted}, there exist $b$ contact points in $L(\K) \cap \partial \B$ whose column matrix $V$ has least singular value at least $1/8$. The affine map $A = V^\dagger L$ satisfies $\{e_1,\dots,e_b\} \subseteq A(\K) \subseteq 8\B_2^b$ and $\Lip(A) \le 8/r_0$. Setting $v = \min\{\sqrt{b}, 4/\zeta\}$ and $F_{ij}(x) = a f_{ij}(A(x))$ gives $F_{ij} \le 32 a v \le 1/2$, $\Lip(F_{ij}) \le 32 a v / r_0 \le 1/(2r_0)$, $\Var_{ij}(F_{ij}(x)) \le \frac{18 a^2}{b v^2} \le \frac{162 a^2}{dm}$, and $\E_{ij}[(1 - F_{ij}(x)/a)_+] \le 4/(v\sqrt{b}) \le 1/4$, verifying \eqref{eq:lower_cond}.

\section{Proof of Theorem~\ref{thm:second_order}}\label{app:second_order}

Assume $\epsilon < 1/2$, since otherwise playing $0$ yields $\reg_T \le T \le 2\epsilon T$. Within an epoch, number rounds from $i = 1, 2, \dots$ and evaluate all quantities before any reset. Set $N_j = \lambda \alpha_j S(z_j)$ and $w_j(u) = B_j^{-1}(u - \mu_j)$, which is well-defined whenever $\|N_j\| \le 1/2$ on preceding rounds (since $B_{j+1} = B_j(I - N_j)$). Define the empirical score and quadratic
\begin{equation}\label{eq:emp_quad}
\hat{r}_i(u) = -\sum_{j=1}^i \alpha_j z_j^\top w_j(u), \qquad \hat{J}_i(u) = \hat{r}_i(u) + \frac{1}{2}\|w_{i+1}(u)\|^2 + \frac{1}{2},
\end{equation}
so that $q_i := \hat{J}_i(\mu_{i+1}) = r(0) + 1/2$, and Algorithm~\ref{alg:second_order} restarts when $q_i \ge 16 + 1/2$. For comparison, let $\psi(u) = (1 + \|u\|^2)/2$, $e_j = \ell_j(a_j) - \E_j[\ell_j(a_j)]$, and define
\[
R_i(u) = \sum_{j=1}^i \big(-\E_j[\alpha_j z_j]^\top w_j(u) + \eta \sigma e_j\big), \quad
J_i(u) = \psi(u) + \sum_{j=1}^i w_j(u)^\top (\E_j[N_j]) w_j(u), \quad
\Gamma_i = \frac{\sigma}{\lambda}\sum_{j=1}^i \tr(\E_j[N_j]).
\]
Call the first $i$ rounds of an epoch an \emph{accurate prefix} if, for all $j \le i$, $\|N_j\| \le 1/2$ and, for all $u \in \R^d$,
\begin{equation}\label{eq:accurate}
|\hat{J}_j(u) - J_j(u)| \le \frac{1}{100} J_j(u), \qquad |\hat{r}_j(u) - R_j(u)| \le \frac{1}{100}\sqrt{J_j(u)}.
\end{equation}

\begin{lemma}[Uniform Accuracy Across Epochs]\label{lem:accuracy}
With probability at least $1 - \delta$, every prefix of every epoch is accurate.
\end{lemma}

\begin{lemma}[Regret Within an Accurate Prefix]\label{lem:epoch_regret}
For any accurate prefix of length $i$, we have $\Gamma_i \le 5\tau$ and, for every $u \in \K_\epsilon = (1-\epsilon)\K$,
\begin{equation}\label{eq:epoch_regret}
2\eta\sigma \sum_{j=1}^i \big[\ell_j(a_j) - \ell_j(u)\big] + q_i \le 12.
\end{equation}
\end{lemma}

\begin{proof}[Proof of Theorem~\ref{thm:second_order}]
On the event of Lemma~\ref{lem:accuracy}, evaluating \eqref{eq:accurate} at $\mu_{i+1}$ gives $q_i \ge 0.99 J_i(\mu_{i+1}) \ge 0$. At any restart, $q_i \ge 16 + 1/2$, so Lemma~\ref{lem:epoch_regret} bounds the regret of every completed epoch by $(12 - q_i)/(2\eta\sigma) < 0$. The final unfinished epoch incurs regret at most $6/(\eta\sigma)$ against any $u \in \K_\epsilon$. Comparing with $(1-\epsilon)u$ for $u \in \K$ by convexity yields
\[
\reg_T \le \frac{6}{\eta\sigma} + \epsilon T = 7\epsilon T = 7\tau^{-3} D\sqrt{hkT}.
\]
Using $\log(1 + x_*) \asymp \min\{x_*, \log(e + x_*^4)\}$ for $x_* > 0$ gives $D\sqrt{h} \asymp \min\{(\omega^2 d n)^{1/4}, d L \sqrt{h}\}$, establishing \eqref{eq:second_order_bound}. Each round performs one loss query, at most two gauge evaluations ($p(X)$ and $V(\mu)$), and $\Ocal(d^2)$ arithmetic operations.
\end{proof}

\subsection{Proof of Lemma~\ref{lem:epoch_regret}}

\paragraph{Step 1: Conditional means and Stein identities.}
Rescaling \citet[Lemma~1]{bakhtiari2026adversarial} yields a convex $(5\kappa/\epsilon)$-Lipschitz extension $F(x) = p(x)\ell_i(x/p(x)) + V(x)$ agreeing with $\ell_i$ on $\K_\epsilon$. Let $f = F / (1 + V(\mu))$ and $f_z = f(\mu + \sigma B z)$. Then $\E_i[Y \mid U_i] = f_z$, $f_0 \le 2$, $f(u) \le \ell_i(u)$ on $\K_\epsilon$, and by convexity of $V$,
\begin{equation}\label{eq:radial_lb}
\E_i[f_z] \ge \frac{\E_i[\ell_i(a_i)] + V(\mu)}{1 + V(\mu)} \ge \E_i[\ell_i(a_i)].
\end{equation}
Let $\rho$ be the law of $z$ and $d\pi = c\, d\rho$. Since $\|z\|^2/(3d) \sim \mathrm{Beta}(d/2, d)$, the density $\rho \propto c^{d-1}$ has Stein kernel $cI$ \citep[Lemma~5.3]{mijoule2019stein}, so $\E_\rho[z b(z)] = \E_\pi[\nabla b(z)]$ for Lipschitz $b$. With $g = \sigma \nabla f(X)$, $\overline{g} = \E_\pi[g]$, and $\overline{H} = \lambda \E_\pi[g z^\top] B^{-1}$, applying the Stein identity to $f_z$ and $z f_z$ gives
\begin{equation}\label{eq:stein_identities}
B^\top \overline{g} = \E_i[Y z], \qquad B^\top \overline{H} B = \lambda \E_i[Y S(z)] \succeq 0,
\end{equation}
where positive semidefiniteness holds by monotonicity of directional derivatives along reflections across $v^\perp$. Taking traces with $\tr(S(z)) = 3d(1 - c(z))$ yields
\begin{equation}\label{eq:trace_id}
\gamma = \tr(B^\top \overline{H} B) = \lambda \E_\pi[g^\top B z], \qquad \E_\rho[f_z] = \E_\pi[f_z] + \frac{\gamma}{3d\lambda}.
\end{equation}
Set $\Pi_i = J_{i-1}''$ and $M_i = B_i^{-\top} B_i^{-1}$. If the preceding prefix is accurate and the epoch continues, $\hat{J}_{i-1}(\mu_i) < 16 + 1/2$, so \eqref{eq:accurate} implies
\begin{equation}\label{eq:spectral_acc}
J_i(\mu_i) = J_{i-1}(\mu_i) < 17, \qquad 0.99 \Pi_i \preceq M_i \preceq 1.01 \Pi_i,
\end{equation}
and hence $\|\mu_i\| < \sqrt{33}$, $\|B_i\| \le 1/\sqrt{0.99}$, and $\|w_i(u)\| \le \sqrt{J_{i-1}(u)} + \sqrt{J_{i-1}(\mu_i)} \lesssim \sqrt{J_i(u)}$.

\paragraph{Step 2: Update size and exponential concentration of perturbations.}
Set $b_* = \log(1 + x_*)$, $\Theta = k + 2H$, and $M = \sigma \kappa \sqrt{d}/\epsilon$. From \eqref{eq:aux_params}--\eqref{eq:alg_params}, direct algebra gives
\begin{equation}\label{eq:param_bounds}
\frac{\Theta}{k}\sigma\omega\sqrt{d} \lesssim \tau^2, \qquad
\beta := \frac{\Theta\sqrt{d}(1+M)}{\sqrt{kT}} \lesssim \tau^3, \qquad
\frac{a_*}{\epsilon^2} \le e^h \;\; (\text{for } h < d).
\end{equation}
Let $D_z = (V(X)/(1 + V(\mu)) - 4)_+ \le \sigma \pi_\K(B z)/[\epsilon(1 + V(\mu))] \le M$. Then $|Y| \lesssim (1 + D_z)(1 + |\nu_i|)$ and
\begin{equation}\label{eq:N_bound}
\|N_i\| + |\tr(N_i)| \lesssim \eta \lambda d |Y| \lesssim \frac{\tau \lambda \beta}{\sqrt{\Theta}}(1 + |\nu_i|),
\end{equation}
which implies $\eta \gamma_i = \E_i[\tr(N_i)] \le 1/4$ and $2\eta \overline{H}_i \preceq \Pi_i$.

For $\|v\| \le 1$ and $\|A\| \le 2$, let $R(z) = |v^\top z|/\sqrt{h} + \pi_\K(Az)/(\omega\sqrt{d})$. Under either $\rho$ or $\pi$, for any $W(z) \ge 1$ with $h = d$ or $\|W\|_{L^2} \le e^h$,
\begin{equation}\label{eq:exp_moment}
\E[W e^{c R^2}] \lesssim \E[W].
\end{equation}
Indeed, for $h = d$, $R$ is bounded; for $h < d$, $R$ is $\Ocal(1/\sqrt{h})$-Lipschitz on $\sqrt{3d}\,\mathbb{S}^{3d-1}$ with $\E_\rho[R] \lesssim 1$ (using \eqref{eq:avg_gauge} when $\kappa = 2d$), so spherical concentration \citep[Theorem~5.1.3]{vershynin2026high} gives $\|e^{c R^2}\|_{L^{2h}} \lesssim 1$, and H\"older's inequality yields \eqref{eq:exp_moment}.

\paragraph{Step 3: Regret and restart score.}
Fix an accurate prefix and write $q = q_i$. Applying Cauchy--Schwarz to the nonnegative quadratic $\hat{J}_i$ whose tangent at $\mu_{i+1}$ is $\hat{r}_i + 1/2$ gives $\hat{r}_i(v) + 1/2 \le 2\sqrt{q \hat{J}_i(v)} - q$. Evaluating at $v = \mu_i$ yields $q \le 4\hat{J}_i(\mu_i) < 69$; evaluating at $v = u \in \K_\epsilon$ with $J = J_i(u)$ yields $R_i(u) \le 3\sqrt{q J} - q$.

In round $j \le i$, define the tangent $p_z(v) = \sigma f_z + g^\top (v - X)$ and the nonnegative convexity slack
\[
P_z(u) = [\sigma \ell_j(u) - p_z(u)] + [\sigma f_0 - p_z(\mu)], \qquad P(u) = \eta \sum_{j=1}^i \E_\pi[P_z(u)].
\]
Using $P_z(u) + \sigma(f_z - \ell_j(u)) = \sigma(f_0 - f_z) + g^\top(\mu - u) + 2\sigma g^\top B z$, taking $\pi$-expectations with $f_0 \le \E_\pi[f_z]$ and \eqref{eq:radial_lb}--\eqref{eq:trace_id}, and summing gives
\begin{equation}\label{eq:slack_regret}
P(u) + \eta\sigma \sum_{j=1}^i \big[\ell_j(a_j) - \ell_j(u)\big] \le R_i(u) + 3\Gamma_i.
\end{equation}
Reflecting $u$ and $\mu$ about $X$ gives $P_z(u) \lesssim \sigma a_* / \epsilon$, so $W = 1 + P_z(u)/(\epsilon\sigma) \lesssim a_*/\epsilon^2$ is admissible in \eqref{eq:exp_moment}. Since $|g^\top(u - \mu) - \sigma(\ell_j(u) - f_0)| \le P_z(u)$ and $\E_\pi[z] = 0$, applying \eqref{eq:exp_moment} with $v = w_j(u)/\sqrt{J_j(u)}$ and summing yields
\[
\sqrt{J} \le 1 + \frac{J - \psi(u)}{\sqrt{J}} \le 1 + C\tau(P(u) + 1).
\]
Substituting into $R_i(u) \le 3\sqrt{q J} - q$ with $q < 69$ and small $\tau$, then inserting into \eqref{eq:slack_regret} with $6\sqrt{q} \le q + 9$, yields
\begin{equation}\label{eq:regret_with_gamma}
P(u) + 2\eta\sigma \sum_{j=1}^i \big[\ell_j(a_j) - \ell_j(u)\big] + q \le 10 + 6\Gamma_i.
\end{equation}

\paragraph{Step 4: Bounding the exploration cost $\Gamma_i$.}
Since $\Pi_j \preceq \Pi_{j+1} \preceq 2\Pi_j$, \eqref{eq:spectral_acc} gives $0.99\gamma_j \le 2\tr(\Pi_{j+1}^{-1}\overline{H}_j)$. Applying \citet[Lemma~4.7]{hazan2026oco} and \citet[Eq.~(26)]{duchi2011adaptive} to $\Pi_{j+1} - \Pi_j = 2\eta\overline{H}_j$ yields
\begin{equation}\label{eq:logdet_sqrt}
0.99 \frac{D}{\tau}\Gamma_i \le \log\det \Pi_{i+1}, \qquad \tr(\sqrt{\Pi_{i+1}}) - d \le \eta \sum_{j=1}^i \tr(\Pi_j^{-1/2}\overline{H}_j).
\end{equation}
Let $C_j = \Pi_j^{-1/2} B_j^{-\top}$, so $C_j C_j^\top \preceq 1.01 I$. Rescaling $C_j z$ into $\K_\epsilon$ gives $g^\top C_j z \le 2\pi_\K(C_j z)(\sigma + P_z(0))$. Applying \eqref{eq:exp_moment} with $A = C_j$ and $W = 1 + P_z(0)/\sigma$ yields $\tr(\Pi_j^{-1/2}\overline{H}_j) \lesssim \lambda\omega\sqrt{d}(\sigma + \E_\pi[P_z(0)])$. By \eqref{eq:regret_with_gamma}, $P(0) \le 10 + 6\Gamma_i + 2/\epsilon$. Combining AM--GM with \eqref{eq:logdet_sqrt} gives
\[
\frac{\log\det \Pi_{i+1}}{2d} \le \log\!\left(\frac{\tr\sqrt{\Pi_{i+1}}}{d}\right) \le \log\!\left(1 + C\frac{\lambda\omega}{\epsilon\sqrt{d}}(1 + \epsilon\Gamma_i)\right) \le 2 b_* (1 + \epsilon\Gamma_i).
\]
Thus $0.99\Gamma_i \le 4\tau(1 + \epsilon\Gamma_i)$, so $\Gamma_i \le 5\tau$ for $\tau \le 1/20$. Substituting into \eqref{eq:regret_with_gamma} proves \eqref{eq:epoch_regret}.

\subsection{Proof of Lemma~\ref{lem:accuracy}}

Stop at the first inaccurate prefix (including its last round) or at $T$. By \eqref{eq:noise}, with probability at least $1 - \delta/2$, all $T$ noises satisfy $|\nu_t| \le \sqrt{\log(4T/\delta)} = \Ocal(\sqrt{\Theta})$, which rules out $\|N_i\| > 1/2$ via \eqref{eq:N_bound}.

For $\|N\| \le 1/2$, set $w = w_i(u)$ and $v = w_{i+1}(u) - w$, so $(I - N)v = N w + \alpha z$ and $\|v\| \le 2(\|N w\| + |\alpha|\|z\|)$. Substituting into \eqref{eq:emp_quad} gives
\begin{equation}\label{eq:quad_inc}
\hat{J}_i(u) - \hat{J}_{i-1}(u) = w^\top N w + \mathcal{R}_i(u), \qquad |\mathcal{R}_i(u)| \le 9\|N w\|^2 + 8\alpha^2\|z\|^2.
\end{equation}
Homogenize the errors into symmetric forms $Q_i, A_i$ on $\R^{d+2}$ via
\[
Q_i[(u, 1, q)] = 2 J_i(u) + q^2, \qquad A_i[(u, 1, q)] = \frac{2}{\tau}\big[(\hat{J}_i - J_i)(u) + q(\hat{r}_i - R_i)(u)\big],
\]
extended homogeneously in the second coordinate. Then $Q_i \succeq Q_{i-1} \succeq Q_0 = I$. Setting $Z_i = Q_i^{-1/2} A_i Q_i^{-1/2}$, proving $\|Z_i\| \le C_*$ implies $|\hat{J}_i(u) - J_i(u)| \le C_* \tau J_i(u)$ and $|\hat{r}_i(u) - R_i(u)| \le \frac{3}{2} C_* \tau \sqrt{J_i(u)}$.

\paragraph{Step 1: One-step exponential moment.}
Let $\Delta_i = A_i - A_{i-1}$. For any predictable $w = (u, \xi, q)$ with $Q_i[w] \le 1$ and $k/2 \le |r| \le \Theta$, we show
\begin{equation}\label{eq:one_step_mgf}
\log \E_i[e^{r \Delta_i[w]}] \le C r^2 v_i, \qquad v_i = \frac{1}{kT} + \frac{\Gamma_i - \Gamma_{i-1}}{\Theta}.
\end{equation}
Set $a = B_i^{-1}(u - \xi \mu_i)$ (so $\|a\| \lesssim 1$, $|\xi|, |q| \le 1$), $l = a^\top z$, $b = |r|\sqrt{1+l^2}(1 + D_z)/\sqrt{kT} \lesssim \beta$, and $L_z = 1 + R(z)^2 + \nu_i^2$. By \eqref{eq:emp_quad} and \eqref{eq:quad_inc}, $r\Delta_i[w] = W - \E_i[W] + U$ with $|W| \lesssim b L_z$ and $|U| \lesssim b^2 L_z$ (using $d \le 2|r|$). For small $\tau$, Taylor's inequality and \eqref{eq:exp_moment} with $m_i = \sigma\omega\sqrt{d}\|B\|/[\epsilon(1 + V(\mu))]$ yield
\[
\log \E_i[e^{r \Delta_i[w]}] \lesssim \E_i[b^2 e^{c L_z / 2}] \lesssim \frac{r^2}{kT}\E_\rho\big[(1 + l^2)(1 + m_i D_z)\big].
\]
By convexity, $f_z + f_{-z} \ge 2 f_0$, which remains valid after capping at $4$ (since $2 f_0 \le 4$). Using $D_z \le (f_z - 4)_+$, symmetry, \eqref{eq:stein_identities}--\eqref{eq:trace_id}, and $f_z - f_0 \le g^\top B z$ yields
\[
\E_\rho[(1 + l^2) D_z] \le \E_\rho[(1 + l^2)(f_z - f_0)] \lesssim \E_\pi[f_z - f_0] + \frac{\gamma_i}{\lambda} \lesssim \frac{\gamma_i}{\lambda}.
\]
Substituting $1/(\epsilon T) = \eta\sigma$ and \eqref{eq:param_bounds} establishes \eqref{eq:one_step_mgf}.

\paragraph{Step 2: Potential across restarts.}
Define $\Psi(t, u) = t e^{k u / \sqrt{t}}$ for $t > 0$, which satisfies $\partial_t \Psi(t, u) = e^v(1 - v/2) \le e/2$ uniformly in $v = ku/\sqrt{t}$. Let $x, y$ be independent uniform points in the unit ball of $\R^{d+2}$, and set
\[
t_i = \left(\frac{k}{\Theta}\right)^2 + \frac{i}{T}, \qquad b_i = 1 + C(\Gamma_i + 2\sqrt{t_i}), \qquad P_i = \E_{x,y}\!\left[\Psi\!\left(t_i,\, \frac{x^\top Z_i y}{2} - b_i\right)\right].
\]
Then $r_i = k/\sqrt{t_i} \in [k/\sqrt{2}, \Theta]$ and $r_i(b_i - b_{i-1}) \ge C r_i^2 v_i$. Writing $K = Q_i^{-1/2} Q_{i-1}^{1/2}$ ($\|K\| \le 1$), $w = Q_i^{-1/2} x$, and $w' = Q_i^{-1/2} y$, polarization of $\Delta_i[w, w']$ together with \eqref{eq:one_step_mgf} at $\pm r_i$ and rotational invariance gives
\[
\E_i[P_i] \le \E_{x,y}\!\left[\Psi\!\left(t_i,\, \frac{x^\top K Z_{i-1} K^\top y}{2} - b_{i-1}\right)\right] \le P_{i-1} + \frac{e}{2T}.
\]
Each epoch starts at $P_0 \le e^{-\Theta} \le 1/T$. Summing over at most $T$ epoch starts and $T$ updates bounds $\E[P_{\mathrm{stop}}] \le 1 + e/2$. By Markov's inequality and two applications of \eqref{eq:averaging}, with probability at least $1 - \delta/2$,
\[
4^{-(d+2)} t_i \exp\!\left[r_i\left(\frac{\|Z_i\|}{8} - b_i\right)\right] \le P_i \le \frac{2 + e}{\delta}.
\]
Since $b_i = \Ocal(1)$, $d + 2 + s = \Ocal(k)$, and $\sqrt{t_i}\log(1/t_i) \le 2/e$, this yields $\|Z_i\| \le C_*$ independently of $\tau$. Choosing $\tau \le 1/(150 C_*)$ proves \eqref{eq:accurate} at the stopping time, completing the proof.

\end{document}